# X-MECH: Participant-Independent Activity Recognition and Sensor-Subset Robustness Using Compact Wearable Representations

Franka Anyama Undie · Victor Agorye Undie · Akomaye Jeremiah Ikwen · Michelle Uke Eraye

RUDN University, Moscow, Russia · Sechenov University, Moscow, Russia · Surefoot International School, Calabar, Nigeria

Abstract—Reducing wearable signals to summary statistics raises two questions: how well do the resulting classifiers generalize to unseen participants, and which sensor groups contribute to recognition? We evaluated X-MECH using 26 mean and standard-deviation descriptors derived from 13 PAMAP2 wearable channels over 200-record activity-aligned windows. Eight-subject leave-one-subject-out evaluation included 9,627 windows representing 12 activities. Under a harmonized evaluation policy, a 500-tree Random Forest achieved $82.81\% \pm 5.38\%$ participant-average accuracy and $80.32\% \pm 7.48\%$ macro-F1, compared with $78.86\% \pm 9.77\%$ accuracy and $76.06\% \pm 11.96\%$ macro-F1 for a fixed-parameter radial-basis SVM; the paired accuracy difference was not significant (Wilcoxon $p = 0.5469$). A controlled 500-tree feature ablation showed 84.30% mean accuracy with 18 acceleration descriptors and 84.59% with 20 acceleration-plus-heart-rate descriptors, versus 82.81% with all 26 descriptors; neither improvement was statistically significant ($p = 0.8438$ for each). Exploratory grouped permutation analyses identified substantial reliance on acceleration channels, but feature dependence varied by participant. The 26-value representation contains 99.0% fewer numerical elements than a 2,600-value reference window, without measured transmission or energy savings. Because original window formation used activity annotations and noncausal interpolation, these findings concern retrospective participant-held-out recognition, not autonomous streaming or clinical deployment.

Index Terms—Activity recognition, explainable artificial intelligence, feature ablation, participant-independent validation, wearable sensors.

## I. INTRODUCTION

Reducing wearable signals to a small set of descriptive statistics can lower the number of values passed to a classifier. Whether those descriptors remain discriminative for unseen individuals—and whether each sensing modality contributes useful information—requires participant-held-out evaluation. Edge computing provides a basis for processing data close to its source [1], including healthcare IoT applications [2]. Surveys describe edge intelligence architectures [3], edge AI [4], information fusion [5], and the convergence of computing and AI at the edge [6]. Healthcare examples include fog-based ECG monitoring [7] and AI-enabled wearable sensing [8]. Explainability has been examined in IoT [9], clinical and remote health applications [10], and wearable analytics [11]. Recent activity-recognition methods use graph attention [12] and hybrid features with transformers [13]. Here we examine a fixed, interpretable feature set rather than propose a new classification algorithm.

The PAMAP2 dataset provides a controlled benchmark for evaluating cross-participant activity recognition [14], [15]. We assess 26 summary features and compare Random Forest and SVM under identical held-out-participant splits. We then retrain four 500-tree Random Forest feature subsets to distinguish the effect of removing a sensor group from the effect of perturbing an already trained model.

X-MECH was presented at an IEEE HealthCom 2026 workshop but was not published in the conference proceedings. The journal analysis adds harmonized classifier metrics, participant-level sensor ablation, and explanation stability and correlation diagnostics. The scope is retrospective benchmark evaluation; it does not establish autonomous streaming performance or clinical utility.

## II. DATA AND METHODS

### A. Dataset and compact representation

The PAMAP2 Protocol recordings contain nine participants performing labeled activities [14], [15]. The recovered pipeline retained 12 activities and 13 channels: heart rate, temperature at hand/chest/ankle, and three accelerometer axes at each of those body locations. Within runs delimited by activity-label changes or timestamp gaps exceeding 0.02 s, missing sensor values were interpolated and complete nonoverlapping windows of 200 records were formed. The sample mean and sample standard deviation of each channel yielded 26 numerical features per window. The resulting dataset contains 9,658 windows; participant 9 contributed only 31 rope-jumping windows and was excluded from the eight-participant primary evaluation (9,627 windows).

An unsummarized $13 \times 200$ window contains 2,600 numerical values. The 26-value representation therefore reduces value count by $(2{,}600-26)/2{,}600 = 99.0\%$. At an illustrative fixed 64-bit representation, the corresponding payloads are 20,800 and 208 bytes before protocol, serialization, metadata, or device-computation overhead. These are analytical quantities, not measured transmission or energy savings.

### B. Participant-independent evaluation

Each LOSO fold held out one of participants 1–8 and trained on the remaining seven. Random forests follow the ensemble framework of Breiman [16]. The original R randomForest analysis used 500 trees and mtry = 5; its earlier manuscript accuracy is retained as a historical result. The new Python Random Forest used 500 trees, max_features = 5, and fold-specific seeds 1000 + participant. The new radial-basis SVM used training-fold-only standardization with fixed $C = 1$ and the implementation default gamma scaling. No nested hyperparameter optimization was undertaken. Both new models used the same precomputed feature windows and subject partitions.

Accuracy counts every test prediction. For each held-out participant, macro-F1 and balanced accuracy average only activity classes present in that participant’s true labels, while predictions into absent classes remain errors. All-12-class macro-F1 is also calculated separately. The unit of paired statistical comparison is the participant ($n = 8$), not an individual window. Mean ± sample standard deviation is reported across LOSO folds.

### C. Explanation and ablation analyses

For exploratory explanation diagnostics, 200-tree Random Forest models were trained on the same LOSO splits. Test-fold permutation importance quantified accuracy loss after a single shuffle of each feature per fold; feature rankings were compared across participants using Spearman correlation. Strong feature correlations were identified from the extracted data. In grouped permutations, all features of a sensor group were shuffled together, with five permutations per group per held-out participant. These analyses use a different tree count from the main 500-tree comparison and should not be interpreted as a direct replication of the original R importance scores.

To assess the effect of sensor-group removal under a common implementation, we additionally retrained a 500-tree scikit-learn Random Forest for each LOSO fold using four feature sets: all 26 descriptors; 18 acceleration descriptors; 20 acceleration and heart-rate descriptors; and 24 acceleration and temperature descriptors. Every configuration used max_features = 5 and random_state = 1000 + held-out subject. Each model was fitted exclusively on the other seven participants. The same accuracy, present-class macro-F1, and present-class balanced-accuracy definitions were applied to all configurations. Subject-level paired accuracy differences against the 26-feature reference were tested using two-sided Wilcoxon signed-rank tests; these exploratory tests were not adjusted for multiple comparisons. The original R temperature-removal study is retained as a separate historical analysis, not pooled with these Python results.

### D. Data integrity and statistical interpretation

The feature table contained 9,658 windows from nine participants; participant 9 contributed 31 windows from a single activity and was excluded from the eight-subject comparison. The remaining 9,627 windows had 26 features and no missing feature cells. Activity coverage was unequal (participant 3: eight classes; participant 4: ten; participant 7: eleven; others: twelve). Statistical comparisons used the participant, rather than the window, as the independent paired unit. Because the original preprocessing used activity annotations to identify continuous runs and within-run interpolation with future observations, reported results should not be interpreted as performance of an autonomous real-time algorithm.

## III. RESULTS

### A. Cross-participant classifier comparison

The original R analysis reported accuracy 82.42% ± 5.51%, macro-F1 80.82% ± 8.01%, and balanced accuracy 80.60% ± 5.97%; the recovered R metric function may omit predictions into classes absent from a test fold, so these original macro metrics should not be presented as harmonized. As shown in Table I, the new Python analysis obtained 82.81% ± 5.38% accuracy, 80.32% ± 7.48% present-class macro-F1, and 80.88% ± 5.76% present-class balanced accuracy for Random Forest. The SVM achieved 78.86% ± 9.77%, 76.06% ± 11.96%, and 78.47% ± 9.41%, respectively. The paired RF–SVM accuracy advantage was 3.95 percentage points (two-sided Wilcoxon $p = 0.5469$), insufficient to conclude a reliable difference with eight participants. All-12-class mean macro-F1 was 74.08% for RF and 69.74% for SVM. Differences between R and Python Random Forest results also reflect nonidentical implementations.

### B. Feature reliance and rank stability

The exploratory 200-tree Random Forest obtained 82.18% mean LOSO accuracy. The mean pairwise Spearman correlation of held-out-subject feature-importance rankings was 0.64. Ankle acceleration X mean ranked among the top five features for all eight held-out participants, with a mean 15.11-percentage-point test-accuracy decrease when permuted. Hand acceleration X mean and heart-rate mean ranked among the top five in seven of eight participants. Twenty-four feature pairs had absolute Spearman correlation exceeding 0.80; notably, ankle acceleration X and Y standard deviations correlated at approximately 0.964. Such redundancy complicates attribution to any single predictor.

### C. Grouped importance and temperature ablation

In the exploratory 200-tree models, grouped permutation produced mean accuracy decreases of 36.17, 25.62, and 20.40 percentage points for ankle, hand, and chest acceleration, respectively; temperature and heart rate produced decreases of 8.26 and 7.70 points. These are model-sensitivity measurements under feature disruption, not causal physiological contributions. In the earlier R retraining study, excluding six temperature summaries yielded 84.82% ± 5.67% accuracy compared with 82.45% ± 6.22% using all 26 features (paired Wilcoxon $p = 0.8438$). The R and Python experiments use different implementations and should not be directly combined.

### D. Matched 500-tree sensor-subset ablation

Tables II and III report the complete eight-subject ablation. Relative to the full 26-feature model, acceleration-only improved participant-average accuracy by 1.49 percentage points and acceleration plus heart rate by 1.78 points; neither paired comparison was significant (both $p = 0.8438$). Acceleration plus temperature was 1.76 points lower ($p = 0.1953$). The reduced models did not improve every participant: both acceleration-only and acceleration-plus-heart-rate improved four of eight held-out participants. These analyses are exploratory and do not establish equivalence or superiority.

TABLE I. Harmonized eight-participant LOSO results (mean ± sample SD).

| Model | Accuracy (%) | Macro-F1 (%) | Balanced acc. (%) |
| --- | --- | --- | --- |
| RF 500 | 82.81 ± 5.38 | 80.32 ± 7.48 | 80.88 ± 5.76 |
| RBF SVM | 78.86 ± 9.77 | 76.06 ± 11.96 | 78.47 ± 9.41 |

TABLE II. Matched 500-tree Random Forest ablation; percentages are means over eight held-out participants. Exploratory paired Wilcoxon p-values are unadjusted.

| Features | Accuracy ± SD | Macro-F1 | Balanced acc. | p vs. full |
|---|---|---|---|---|
| All 26 | 82.81 ± 5.38 | 80.32 | 80.88 | — |
| Acceleration 18 | 84.30 ± 4.77 | 82.07 | 82.02 | 0.8438 |
| Accel + HR 20 | 84.59 ± 5.24 | 82.27 | 82.52 | 0.8438 |
| Accel + temp. 24 | 81.04 ± 7.11 | 78.21 | 79.19 | 0.1953 |

TABLE III. Held-out-participant accuracy (%) for each feature subset.

| Subject | All 26 | Accel. 18 | Accel.+HR 20 | Accel.+temp. 24 |
|---|---|---|---|---|
| 1 | 80.35 | 80.11 | 78.10 | 80.03 |
| 2 | 86.26 | 84.20 | 84.81 | 84.27 |
| 3 | 85.45 | 89.15 | 90.99 | 81.06 |
| 4 | 84.09 | 84.17 | 79.13 | 88.26 |
| 5 | 70.92 | 86.86 | 87.68 | 67.01 |
| 6 | 85.61 | 84.41 | 86.66 | 83.44 |
| 7 | 87.90 | 90.06 | 90.41 | 88.68 |
| 8 | 81.89 | 75.44 | 78.97 | 75.59 |

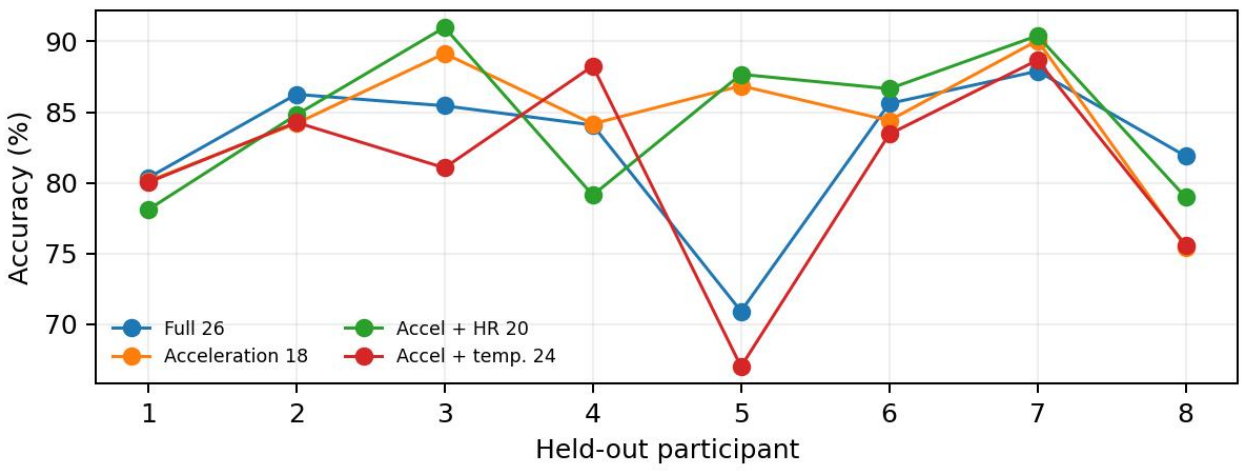

Fig. 1. Accuracy varies across held-out participants and feature subsets; means alone conceal this variation.

The acceleration-plus-heart-rate subset attained the highest mean accuracy (84.59%), versus 82.81% for the full model. Its 1.78-percentage-point difference was not statistically significant (paired Wilcoxon $p = 0.8438$). The acceleration-only subset averaged 84.30% ($p = 0.8438$), while acceleration plus temperature averaged 81.04% ($p = 0.1953$). Four participants improved with acceleration alone and four with acceleration plus heart rate; these results do not establish a generally superior sensor configuration.

# IV. DISCUSSION

## A. Biomedical relevance and interpretation

These results are relevant to future research in wearable mobility observation and rehabilitation monitoring, but PAMAP2 contains protocol-labeled physical activities rather than clinical outcomes. The full feature set was not numerically best in the matched Python ablation: acceleration alone and acceleration plus heart rate yielded higher average accuracy, but neither differed significantly from the full model. Benefits varied by held-out participant; feature reduction must therefore be evaluated at the participant level rather than inferred from an aggregate score. The findings motivate targeted sensor-selection studies and prospective validation, not a recommendation to remove temperature or heart-rate sensors from clinical devices. Correlated predictors and retraining can explain why grouped permutation reliance differs from sensor-removal effects.

## B. Critical preprocessing limitation

The recovered preprocessing identifies activity runs partly from the ground-truth activity identifier and interpolates within those runs using information from both directions in time. In live inference, true activity labels are unknown and future samples may not be available. Consequently, these experiments evaluate a retrospective, label-informed segmentation pipeline rather than a validated online streaming algorithm. A fair deployment-oriented test must recreate windows without using activity labels, apply strictly causal imputation, and rerun the full LOSO comparison on raw PAMAP2 sequences. The present feature-only CSV cannot support that reconstruction.

## C. Further limitations

Only eight participants contributed to the primary analysis, and some held-out participants lacked one or more activity classes. Present-class and all-12-class macro-F1 answer different questions; the latter is lower when activities are absent. Hyperparameters were fixed without nested participant-level tuning. The four feature subsets were compared on the same label-informed windows, not on a label-free streaming reconstruction. The raw 2,600-dimensional sequence baseline, prospective device-level evaluation, latency, battery usage, and network traffic were not measured. The LOSO training sets overlap, and the exploratory Wilcoxon tests have limited power and were not corrected for multiple comparisons. An alternative feature table was examined during development, but its generation pipeline could not be verified and it is not used as evidence for deployment readiness.

# V. CONCLUSION

On retrospective, activity-aligned PAMAP2 windows, compact wearable descriptors supported participant-held-out activity recognition. A matched 500-tree ablation found numerically higher mean accuracy for 18 acceleration-only features (84.30%) and 20 acceleration-plus-heart-rate features (84.59%) than for all 26 features (82.81%), without statistically established improvements. Together with the grouped-importance analyses, these results highlight the distinction between model reliance and the incremental value of a sensor group. The next essential validation is a timestamp-based, label-free, causally imputed raw-recording pipeline, followed by external and clinically relevant evaluation.

# DATA AVAILABILITY AND REPRODUCIBILITY

The PAMAP2 benchmark is available from the UCI Machine Learning Repository [15]. The study used a derived 26-feature table, archived participant-level outputs, and Python analysis scripts. The code and derived outputs must be deposited in an accessible repository before submission; no repository DOI or URL is claimed here. The original raw-recording preprocessing was not independently reproduced.

## ETHICS AND DISCLOSURES

Ethics approval: This study is a secondary analysis of the publicly released PAMAP2 benchmark. No new participants were recruited and no new human-subject measurements were collected. The original dataset publication and repository are cited. No new institutional approval is claimed for this secondary computational analysis. Funding and competing-interest statements should reflect the authors’ actual circumstances; no funding source or conflict has been asserted without documentation. ChatGPT (OpenAI) assisted with drafting and revising manuscript text, Python analysis code, numerical summaries, and document formatting; the authors remain responsible for the scientific content and must approve the final text.